\documentclass[11pt,a4paper]{article}
\usepackage[T1]{fontenc}
\usepackage[utf8]{inputenc}
\usepackage{newtxtext,newtxmath}
\DeclareSymbolFont{txletters}{OML}{txmi}{m}{it}
\DeclareMathSymbol{\star}{\mathbin}{txletters}{"3F}
\usepackage[a4paper,margin=1in]{geometry}
\usepackage{microtype}

\usepackage{amsmath}
\usepackage{array}
\usepackage{booktabs}
\usepackage{multirow}
\usepackage{graphicx}
\usepackage{float}
\usepackage{placeins}
\usepackage[font=small,labelfont=bf]{caption}

\usepackage{listings}
\makeatletter
\AtBeginDocument{%
  \@ifundefined{c@lstlisting}{\newcounter{lstlisting}}{}%
}
\makeatother
\makeatletter
\renewcommand\subsubsection{\@startsection{subsubsection}{3}{\z@}%
  {-3.25ex \@plus -1ex \@minus -.2ex}%
  {1.0ex \@plus .2ex}%
  {\normalsize\itshape}}
\makeatother

\usepackage{url}
\usepackage[hidelinks]{hyperref}
\hypersetup{
  pdftitle={SAFE: Selective Abstention and Fusion of Experts with LLM Reranking for Knowledge Graph Completion},
  pdfauthor={Rui Yang, Shishi Tang, Zhipeng He, Yuxuan Li, Mengling Feng, Yi Zhou, Jianping Man},
  pdfkeywords={Knowledge fusion, Knowledge graph completion, Large language model}
}
\newcommand{\rev}[1]{#1}
\newcommand{\revb}[1]{#1}

\begin{document}

\title{SAFE: Selective Abstention and Fusion of Experts with LLM Reranking for Knowledge Graph Completion}

\author{%
  Rui Yang$^{1}$, Shishi Tang$^{1}$, Zhipeng He$^{1}$, Yuxuan Li$^{1}$,\\
  Mengling Feng$^{2}$, Yi Zhou$^{1,*}$, Jianping Man$^{1,\dagger}$\\[0.9em]
  {\small $^{1}$Zhongshan School of Medicine, Sun Yat-sen University, Guangzhou, 510080, Guangdong, China}\\
  {\small $^{2}$Saw Swee Hock School of Public Health and Institute of Data Science,}\\
  {\small National University of Singapore, Singapore 119077}}

\date{}

\maketitle

\begingroup
\renewcommand\thefootnote{\fnsymbol{footnote}}%
\footnotetext[1]{Corresponding author. E-mail: \href{mailto:zhouyi@mail.sysu.edu.cn}{zhouyi@mail.sysu.edu.cn}.}
\footnotetext[2]{Co-corresponding author. E-mail: \href{mailto:manjp3@mail.sysu.edu.cn}{manjp3@mail.sysu.edu.cn}.}
\endgroup

\begin{abstract}
Knowledge graph completion (KGC) models provide complementary structural and semantic evidence, yet their relative performance varies across datasets, relations, and prediction directions. \rev{Large language model (LLM) reranking is a double-edged sword, promoting a buried correct answer on some queries and overwriting an already-correct top-ranked entity on others.} We propose SAFE (Selective Abstention and Fusion of Experts), a two-level information-fusion framework. At the score level, Relation-Adaptive Dynamic Fusion (RADF) combines heterogeneous experts using relation- and direction-specific statistics without training a gating network, producing a reliable base ranking. At the decision level, a selectively fine-tuned reranker either promotes one listed candidate to rank one or returns an abstention token, leaving the fused ranking unchanged. Training targets are determined by whether the gold entity is present in the candidate pool, rather than by the model's assessment of its own correctness. On WN18RR and FB15k-237, SAFE increases Hits@1 from 65.00 to 69.48 and from 35.95 to 42.17, surpassing recent candidate-constrained reranking methods on all shared metrics, with the same positive trend on YAGO3-10. These results indicate that conditioning abstention supervision on evidence availability is a practical and safe route to incorporating LLM semantic evidence into candidate ranking.
\end{abstract}


\section{Introduction}
\label{sec:introduction}

Knowledge graphs (KGs) support many modern AI applications, including question-answering systems \cite{sun2019pullnet}, recommendation engines \cite{huang2018improving}, and precision-medicine applications \cite{chandak2023building}. They represent entities and relations in graph form, providing a structured basis for semantic reasoning. However, knowledge acquisition is costly, and many KGs contain missing entities and relations. These gaps weaken downstream applications and knowledge services. Knowledge graph completion (KGC) addresses this problem by inferring missing facts.

KGC methods draw on several model families with distinct inductive biases. Geometric embedding models \cite{bordes2013translating, sun2019rotate} represent relations as algebraic operations in latent space. Text-based and pretrained language models (PLMs) \cite{wang2022simkgc, chen2023dipping} exploit lexical semantics from entity descriptions. Graph neural networks (GNNs) \cite{zhu2021neural} aggregate multi-hop structural evidence. Large language models (LLMs) offer general language understanding and reasoning capabilities that can be coupled with structured knowledge \cite{pan2024unifying, wei2022emergent}. These model families are complementary rather than interchangeable. Their reliability varies across datasets, relations, and prediction directions, and no single family is uniformly superior. KGC can therefore be viewed as an information-fusion problem that integrates heterogeneous evidence based on their reliability.

\begin{figure}[!t]
  \centering
  \includegraphics[width=0.62\linewidth]{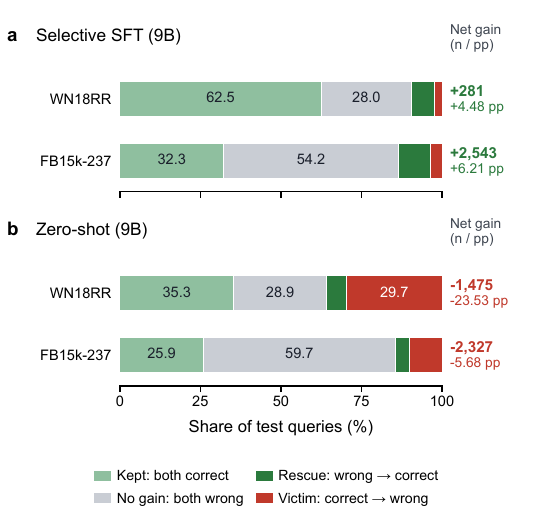}
  \caption{\rev{Per-query reranking outcomes relative to RADF on WN18RR and FB15k-237 using the same 9B backbone. (a) Selective supervised fine-tuning yields more rescues than victims, producing positive net gains on both datasets. (b) Zero-shot reranking yields more victims than rescues, producing negative net gains on both datasets. Bars show the share of test queries in each outcome category. Net gain equals rescues minus victims, reported as query counts and Hits@1 changes in percentage points.}}\label{fig:ledger}
\end{figure}

Despite the competitive performance of these model families, two reliability problems remain. First, expert strengths are uneven: SimKGC is the strongest reproduced expert on WN18RR whereas NBFNet leads on FB15k-237, which motivates modeling relation- and direction-specific differences at the score level. Second, LLM reranking can promote a correct candidate from a lower rank, but an incorrect commitment can displace an already-correct top-1 prediction. When the gold entity is absent from the candidate pool, committing to a listed candidate cannot correct the ranking. We quantify this behavior using a per-query ledger (Figure~\ref{fig:ledger}). Each outcome is classified as a rescue, victim, kept, or no-gain case, and the net gain equals the number of rescues minus the number of victims. Zero-shot reranking has a negative net gain on both datasets, even when the model can answer ``unknown''. Selective fine-tuning turns the net gain strongly positive. The difference is not whether the model can read the semantics, but whether it has learned when not to act.

The Selective Abstention and Fusion of Experts (SAFE) architecture addresses this diagnosis. \rev{Its} key design choice is to supervise abstention using candidate availability rather than the model's assessment of its own correctness. For each query, the target is the gold answer if the gold entity is in the candidate pool, and an abstention token otherwise. KGC satisfies the three conditions that make such supervision sound: closed-set candidates, a reliable structural fallback ranking, and candidate availability that is decidable at training time.

We therefore propose \textbf{SAFE}, which instantiates this strategy in two complementary stages. At the score level, Relation-Adaptive Dynamic Fusion (RADF) combines experts using relation- and direction-specific development performance together with a label-free score-dispersion statistic computed on the evaluated split. This gate-free rule produces the candidate ranking used by the next stage. At the decision level, a selectively fine-tuned LLM either promotes one listed candidate or returns an abstention token. Abstention and invalid outputs both retain the RADF order, so the final prediction remains within the candidate-constrained KGC space.
Our contributions are as follows:

\begin{itemize}
    \item We formulate candidate-constrained KGC as a two-level fusion problem: score-level combination of heterogeneous experts, together with candidate-level semantic refinement and an explicit fallback.
    \item We develop RADF, a gate-free fusion rule that adapts to relations and prediction directions. \rev{It outperforms uniform and rank-based fusion rules on both datasets without any gating-network training.}
    \item We introduce selective reranking supervised by candidate availability rather than model correctness. \rev{The abstention branch never falls below the fused ranking, and this supervision outperforms always-answer and correctness-supervised alternatives under matched training budgets.}
    \item On three benchmarks, SAFE outperforms recent candidate-constrained reranking methods on all shared metrics.
\end{itemize}

\section{Related work}\label{sec:related-work}
KGC models obtain evidence from graph topology, entity text, and learned representations. These sources differ in both form and reliability. We therefore organize the literature by the type and level of information being fused. This organization clarifies the two gaps addressed by SAFE: adaptive score-level integration of heterogeneous experts and selective decision-level integration of an LLM.

\subsection{Heterogeneous evidence for KGC}

Structural embedding methods estimate the plausibility of triples based on interactions in a latent space. \rev{TransE represents a relation as a translation between entity embeddings \cite{bordes2013translating}, and RotatE expresses relations as rotations in the complex plane \cite{sun2019rotate}.} Carefully tuned embedding baselines can remain competitive, so controlled optimization is essential when attributing gains to architecture \cite{kadlec2017knowledge}. However, their predictions primarily reflect observed graph structure and the geometry imposed by the scoring function.

\rev{Text-enhanced methods provide a complementary semantic signal, ranging from sequence classification over textualized triples \cite{yao2019kg,wang2021structure,lv2022pre} and joint embedding--language-model training \cite{wang2021kepler} to sequence-to-sequence generation \cite{saxena2022sequence,chen2022knowledge}.} SimKGC learns query--entity matching with contrastive bi-encoders \cite{wang2022simkgc}, and CSProm-KG injects structural knowledge through continuous prompts \cite{chen2023dipping}.

\rev{Graph neural reasoning supplies another form of evidence, encoding multi-hop structure through relation-specific convolution \cite{schlichtkrull2018modeling}, composition-based message passing \cite{vashishth2020composition}, or graph attention \cite{nathani2019learning}.} NBFNet propagates relation-conditioned messages over paths and learns a query-dependent representation of multi-hop connectivity \cite{zhu2021neural}.

Thus, embedding, text, and message-passing models encode different aspects of a triple. Their comparative strengths may vary with relation semantics, graph density, relation cardinality, and prediction direction. This variability motivates the combination of their outputs and raises questions about the reliability of a globally fixed fusion rule.

\subsection{Ensemble and adaptive score-level fusion for KGC}

Ensemble learning combines predictors with complementary errors. In KGC, a probabilistic ensemble approach characterizes embedding scoring functions and optimizes their combination parameters \cite{WANG20221041}. RelEns-DSC instead searches validation data for relation-specific weights, allowing embedding models to specialize by relation \cite{yue-etal-2023-relation}. Moving beyond embedding-only ensembles, DynaSemble combines textual and structure-based KGC models. It learns query-dependent weights from summary statistics of their score distributions \cite{nandi-etal-2024-dynasemble}. These studies establish two observations central to multi-source KGC: complementary experts can outperform a single model, while fixed global weights may be insufficient.

These approaches also leave unresolved design choices. Probabilistic ensembles derive global combination parameters, relation-aware ensembles do not distinguish prediction direction, and DynaSemble learns a query-dependent MLP gate from held-out labeled data. Moreover, geometric, textual, and graph-neural experts produce scores with incompatible scales and confidence semantics. These approaches therefore do not jointly provide a gate-free fusion rule that combines relation- and prediction-direction-specific historical reliability with score-dispersion statistics on the evaluated split. RADF addresses this score-level fusion setting.

\subsection{LLMs and candidate-constrained KGC}

LLMs extend KGC with parametric knowledge and language-based semantic discrimination. Existing work uses them to enrich descriptions or contexts, verbalize graph evidence, score triples, or directly predict missing entities. \rev{FTL-LM fuses topology contexts and logical rules into language-model representations \cite{lin2023fusing}, and KG-LLM applies instruction tuning to link prediction and relation classification \cite{yao2023exploring}.} KICGPT generates supportive contexts from graph triples \cite{wei2024kicgpt}, recently extended to a journal-length treatment in KICGPTv2 \cite{wei2026kicgptv2}. \rev{Further systems enhance descriptions or structure \cite{xu-etal-2024-multi}, add contextual or subgraph constraints \cite{yang2024enhancing,yang2025gs}, or align structural representations with the language-model space \cite{liu2025enhancing}.}

Direct generation is difficult to reconcile with conventional transductive KGC, in which predictions must belong to a fixed entity set and exact identity matters. Candidate-constrained methods therefore separate retrieval from semantic refinement. DIFT retrieves candidates with a lightweight KGC model and fine-tunes an LLM to discriminate among them \cite{liu2024finetuning}. KC-GenRe uses constrained generative reranking to produce a valid ordering of retrieved entity identifiers \cite{wang2024kcgenre}. This retrieve--then--rerank design reduces entity mismatch and limits the output space. However, its performance remains bounded by the recall and bias of the upstream retriever. A recent systematic study of listwise reranking with candidate filtering finds that short lists on the order of 10--30 candidates are a favorable operating point for listwise LLM rerankers \cite{remy2026beyond}, \rev{which is consistent with the default pool size $N{=}20$ used throughout this work.}

\subsection{Selective prediction and decision-level fusion}

Selective prediction augments a predictor with a reject option and evaluates the trade-off between coverage and decision risk. Post-hoc selective classification constructs a rejector from the confidence scores of a trained network \cite{geifman2017selective}. SelectiveNet jointly optimizes prediction and selection under a target-coverage constraint \cite{geifman2019selectivenet}. Deep Gamblers reformulates an $m$-class problem as an $(m+1)$-class problem whose additional output represents abstention \cite{liu2019deepgamblers}. These methods implement rejection either after training or as an explicitly learned decision. This line descends from Chow's classical reject option \cite{chow1970optimum} and includes learning-to-defer formulations in which the predictor hands selected instances to an expert at a cost \cite{mozannar2020consistent}. SAFE belongs to this lineage with one structural difference: the reject action is not to leave the query unanswered but to fall back to \rev{a default policy, the RADF ranking, which is free and always available}. \rev{The risk of the rejection branch equals that of the default policy by construction.}

\rev{Conformal prediction offers a training-free route to guaranteed coverage, with calibrated answer-set prediction applied to knowledge graph embeddings \cite{zhu2025conformalized} and to link prediction on graph neural networks \cite{zhao2024conformalized}. These methods certify that the returned set contains the gold answer with a chosen probability, but they do not alter the ranking within the set and rely on exchangeability assumptions; \S\ref{subsec:calibration} compares SAFE against a split-conformal baseline directly on our fused scores.}

\rev{None of the candidate-constrained rerankers above conditions its abstention supervision on candidate availability: they either provide no abstention at all or supervise it with correctness-oriented signals, which conflates ``the model may be wrong'' with ``the answer is not recoverable from the candidate list''.} \rev{The role of abstention in SAFE differs from that in candidate-constrained reranking and standard selective classification.} An abstained query is not left unanswered; instead, the score-level fusion ranking is retained. The selective LLM is therefore a decision-level fusion module with an explicit fallback, not a standalone classifier. RADF first combines the retrieval experts, after which the abstention-enabled reranker revises or retains the fused ranking. To our knowledge, existing KGC work has not combined relation- and direction-adaptive multi-expert retrieval with a validated LLM output that can defer to the retrieval ranking. SAFE addresses this setting through \rev{two-level} score- and decision-level fusion.

\section{Methodology}\label{sec:methodology}

\subsection{Problem formulation}\label{subsec:formulation}
Let a KG be $\mathcal{G}=(\mathcal{E},\mathcal{R},\mathcal{T})$, where $\mathcal{E}$ and $\mathcal{R}$ are the entity and relation sets. The observed triples form $\mathcal{T}\subseteq\mathcal{E}\times\mathcal{R}\times\mathcal{E}$. A query is either $q=(h,r,?)$ for tail prediction or $q=(?,r,t)$ for head prediction. Let $e_q^\star$ denote the evaluated gold entity. Let $\mathcal{E}^{\mathrm{eval}}_q$ denote the entity set retained by the benchmark evaluation protocol after any protocol-specific exclusions. The task is to rank $e_q^\star$ above the remaining candidates. A scoring function $F(q,e)$ should therefore satisfy
\begin{equation}
\label{eq:ranking-objective}
F(q,e_q^\star)>F(q,e),
\quad \forall e\in\mathcal{E}^{\mathrm{eval}}_q\setminus\{e_q^\star\}.
\end{equation}
We use $d\in\{\mathrm{tail},\mathrm{head}\}$ to denote the prediction direction. Equation~\eqref{eq:ranking-objective} states the corresponding ranking objective.

SAFE casts KGC as hierarchical information fusion. The first level combines scores from heterogeneous KGC experts and produces an ordered candidate list $\mathcal{C}_{N}(q)=[c_1,\ldots,c_N]$. The second level combines this ranking with semantic evidence from an LLM. The LLM returns either one candidate in $\mathcal{C}_{N}(q)$ or an abstention token $\varnothing$. A valid candidate is promoted to rank one, whereas abstention or any invalid output preserves the fused ranking. This validation step restricts the final ranking to $\mathcal{E}$.

\subsection{Framework overview}\label{subsec:overview}
We propose \textbf{SAFE}, a two-level framework for information fusion. Its design follows two observations. First, KGC experts encode different evidence, and their reliability may vary across relations and prediction directions. Second, an LLM can resolve semantic ambiguity in a strong candidate list. However, an incorrect intervention can demote an already correct top-ranked entity.

\begin{figure}[!t]
  \centering
  \includegraphics[width=1.0\linewidth]{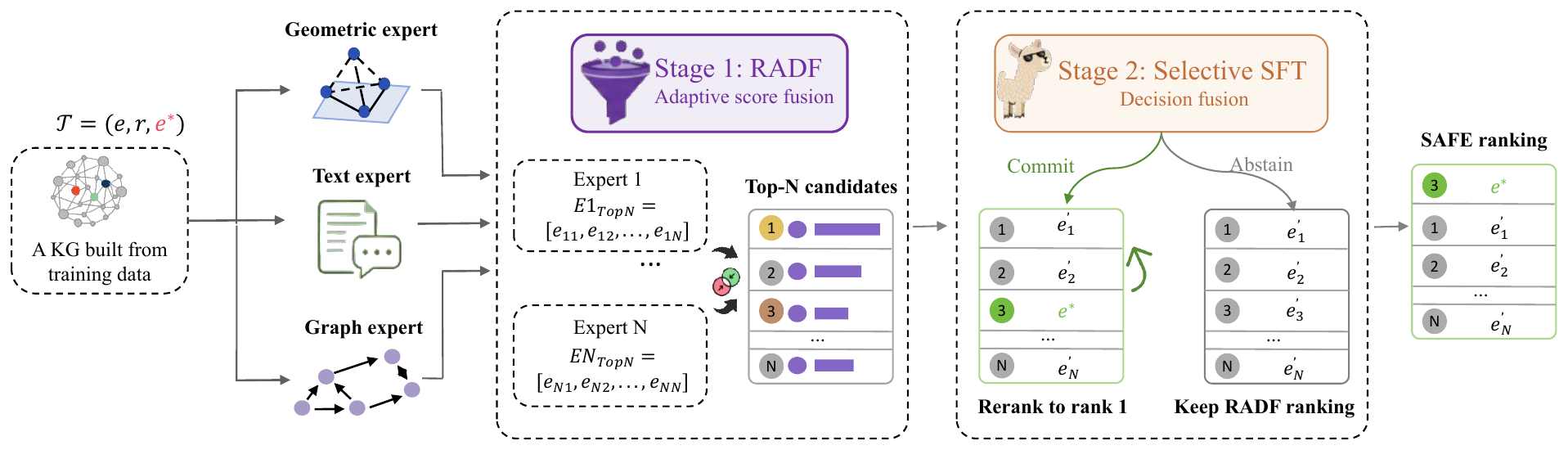}
  \caption{Overview of SAFE\@. Stage~1 aligns and combines heterogeneous KGC experts through score-level fusion. Stage~2 performs abstention-enabled decision-level fusion with an explicit fallback. The LLM either promotes one listed candidate or abstains ($\varnothing$) and retains the RADF ranking; an invalid output is mapped to the same keep action.}
  \label{fig:safe_overview}
\end{figure}

SAFE separates the two fusion operations, as shown in Figure~\ref{fig:safe_overview}. \textbf{Stage~1} performs score-level fusion with RADF. It combines $K$ heterogeneous experts based on development-set reliability and a label-free score-dispersion statistic, producing a relation-aware and direction-aware candidate ranking. \textbf{Stage~2} performs decision-level fusion with an explicit fallback. A selectively fine-tuned LLM either promotes one listed candidate or abstains.

\subsection{Stage 1: Multi-Expert Relation-Adaptive Dynamic Fusion}\label{subsec:method_radf}

\subsubsection{Heterogeneous expert pool and candidate generation}
Let $\mathcal{M}=\{m_1,\ldots,m_K\}$ be a set of KGC experts. The set can include geometric embedding, text-based, and graph neural models that capture complementary structural and semantic evidence. For a query $q$, expert $m_k$ returns
\begin{equation}
\label{eq:expert-scores}
\mathcal{S}_{q}^{(k)}=\bigl\{\,(e,\,s_{q}^{(k)}(e))\;\big|\;e\in \mathcal{C}_{q}^{(k)}\,\bigr\},
\end{equation}
where $\mathcal{C}_{q}^{(k)}$ is its candidate set and $s_q^{(k)}(e)$ is the score assigned to entity $e$. RADF first forms the candidate union
\begin{equation}
\label{eq:candidate-union}
\mathcal{U}(q)=\bigcup_{k=1}^{K}\mathcal{C}_{q}^{(k)},
\end{equation}
so every entity proposed by at least one expert can receive a fused score. This union reduces dependence on the candidate coverage of any single expert.

\subsubsection{Cross-expert score alignment}
Raw scores may represent distances, logits, or similarities and are therefore not directly comparable. RADF converts distance-based outputs to a larger-is-better scale. An entity missing from an expert list receives that expert's minimum score for the query. The resulting scores are then normalized within the query:
\begin{equation}
\label{eq:score-normalization}
\tilde{s}_{q}^{(k)}(e)=\operatorname{Norm}\!\left(s_{q}^{(k)}(e)\right), \quad e\in\mathcal{U}(q),
\end{equation}
where $\operatorname{Norm}(\cdot)$ denotes the min-max normalization used in the reported experiments. This operation maps each expert's scores to $[0,1]$ while preserving their within-query order.

\subsubsection{Relation- and direction-aware performance prior}
 RADF models expert reliability for relation $r$ and direction $d$ using development data derived from the original validation split. Let $Q_{r,d}^{\mathrm{dev}}$ contain the development queries for a relation-direction pair. The corresponding mean reciprocal rank of expert $m_k$ is
\begin{equation}
\label{eq:performance-statistic}
P_{k,r,d}
=\frac{1}{\bigl|Q_{r,d}^{\mathrm{dev}}\bigr|}
\sum_{q\in Q_{r,d}^{\mathrm{dev}}}
\frac{1}{\operatorname{rank}_{m_k}\!\left(e_q^\star\mid q\right)},
\end{equation}
where the reciprocal rank is zero when $e_q^\star$ is absent from the expert list. We normalize these values as
\begin{equation}
\label{eq:performance-prior}
w^{\mathrm{perf}}_{k,r,d}
=
\frac{P_{k,r,d}+\epsilon}{\sum_{j=1}^{K}\bigl(P_{j,r,d}+\epsilon\bigr)},
\end{equation}
where $\epsilon>0$ is a smoothing constant. The prior assigns more weight to experts that perform well for the same relation and direction. It is fixed before evaluation on the official test split. An unseen relation receives the uniform prior $1/K$.

\subsubsection{Score-dispersion prior}
The performance prior summarizes historical ranking quality. RADF complements it with a dispersion statistic computed from the score distributions of the expert outputs. For expert $m_k$, relation $r$, and direction $d$, this statistic is
\begin{equation}
\label{eq:dispersion-statistic}
\mathcal{V}_{k,r,d}
=
\operatorname{Var}\!\left(
\bigl\{\, s_{q}^{(k)}(e)
\;\big|\; q\in Q_{r,d}^{\mathrm{eval}},\; e\in\mathcal{C}_{q}^{(k)} \,\bigr\}
\right).
\end{equation}
Distance-based scores are mapped before computing the variance. The variance is computed over these raw, distance-mapped scores $s_{q}^{(k)}(e)$ rather than the normalized values $\tilde{s}_{q}^{(k)}(e)$ of Eq.~\eqref{eq:score-normalization}; min--max normalization is applied only when the fused score of Eq.~\eqref{eq:radf-score} is formed. A larger value indicates a wider spread of the pooled raw scores for the relation-direction pair; this is a heuristic defined within the fixed scoring convention of each expert, not a cross-expert measure of answer separability. The normalized dispersion prior is
\begin{equation}
\label{eq:dispersion-prior}
w^{\mathrm{disp}}_{k,r,d}
=
\frac{\mathcal{V}_{k,r,d}+\epsilon}{\sum_{j=1}^{K}\bigl(\mathcal{V}_{j,r,d}+\epsilon\bigr)}.
\end{equation}
This prior is label-free: it summarizes only the dispersion of expert scores, uses no gold annotations, and is computed from the score distributions of the split being evaluated. The performance prior and the interpolation coefficient $\beta_d$, in contrast, are fixed on development data before official test evaluation.

\subsubsection{Adaptive convex fusion and candidate construction}
RADF combines the two priors by convex interpolation:
\begin{equation}
\label{eq:fusion-weight}
\lambda_{k,r,d}
=
\beta_d\, w^{\mathrm{perf}}_{k,r,d}
+\bigl(1-\beta_d\bigr)\, w^{\mathrm{disp}}_{k,r,d},
\qquad
\sum_{k=1}^{K}\lambda_{k,r,d}=1.
\end{equation}
The coefficient $\beta_d\in[0,1]$ controls the contribution of the two signals and is selected on the development data for each prediction direction \revb{(sensitivity sweep in Table S1 of the Supplementary Material)}. The fused score is
\begin{equation}
\label{eq:radf-score}
S_{\mathrm{RADF}}(q,e)
=
\sum_{k=1}^{K}\lambda_{k,r,d}\,\tilde{s}_{q}^{(k)}(e),
\qquad e\in\mathcal{U}(q),
\end{equation}
where $\lambda_{k,r,d}$ is renormalized over the active experts if an expert returns no candidate for $q$. The top $N$ entities form the input to Stage~2:
\begin{equation}
\label{eq:candidate-ranking}
\mathcal{C}_{N}(q)
=
\operatorname{TopN}_{e\in\mathcal{U}(q)}S_{\mathrm{RADF}}(q,e).
\end{equation}
Equations~\eqref{eq:expert-scores}--\eqref{eq:candidate-ranking} define three levels of candidate sets. Each expert supplies a candidate set $\mathcal{C}_{q}^{(k)}$, and RADF computes the fused ranking $\mathcal{R}_{\mathrm{RADF}}(q)$ over their union $\mathcal{U}(q)$. \revb{The fused scores are retained for the top 100 entities of this ranking.} The reranker receives only the Top-$N$ list $\mathcal{C}_{N}(q)$. The reported RADF output is the full fused ranking over $\mathcal{U}(q)$, not only its Top-$N$ prefix. A gold entity outside $\mathcal{C}_{N}(q)$ can therefore still receive a finite reported rank, which is why case studies may list gold ranks larger than $N$ (e.g., rank 32 with $N=20$).
Stage~1 requires no joint expert training and learns no separate gating network.

\subsection{Stage 2: Selective SFT reranking with abstention}\label{subsec:sft}

\subsubsection{Path-free input construction}
Stage~2 converts the RADF list into an instruction-tuning instance. The expert pool of Stage~1 combines heterogeneous models, including graph-neural experts such as NBFNet, whose message-passing computation implicitly aggregates path-based structural evidence. Path information is therefore consumed up front, at the score level of Stage~1, and the fused scores already encode the structural signal before decision-level fusion. We deliberately omit verbalized relation paths because Stage~2 performs semantic decision fusion over the fixed candidate evidence from Stage~1. This choice avoids a separate path-extraction pipeline and keeps input length independent of the number and length of retrieved paths. It also isolates Stage~2 from additional structural reasoning. The input contains the incomplete triple, the known entity description, and the candidate descriptions:
\begin{equation}
\label{eq:sft-input}
\mathcal{I}(q)
=
\mathcal{T}_{inst}
\;\oplus\; q
\;\oplus\; \operatorname{Desc}(e_{\mathrm{known}})
\;\oplus\!\!
\bigoplus_{c_i\in\mathcal{C}_{N}(q)}\!\! \operatorname{Desc}(c_i),
\end{equation}
where $\mathcal{T}_{inst}$ is the instruction template and $\oplus$ denotes text concatenation. The template instructs the model to return one candidate name or $\varnothing$. Generation is not vocabulary-constrained. Instead, post-processing accepts only an exact candidate match and maps any other output to the keep action defined below. Entity descriptions are retrieved from the description corpus of CP-KGC \cite{yang2024enhancing}, the same corpus used by the PLM experts in the expert pool.

\subsubsection{Candidate-availability-aware supervision and fine-tuning}
For each supervised query, we set the target to
\begin{equation}
\label{eq:sft-target}
y_q =
\begin{cases}
\operatorname{Name}(e_q^\star), & e_q^\star \in \mathcal{C}_{N}(q),\\[2pt]
\varnothing, & e_q^\star \notin \mathcal{C}_{N}(q)
\end{cases}.
\end{equation}
Thus, the supervision associates abstention with candidate unavailability. The model is trained to return $\varnothing$ when the gold entity is outside the supplied list. \rev{On out-of-pool queries, any in-pool commitment is ranking-invariant for the gold entity, because promotion reorders only the top-$N$ prefix and the gold rank already exceeds $N$. Victim cases, which overwrite an already-correct top-1, therefore occur only on in-pool queries.} This target introduces neither a separate confidence threshold nor a general uncertainty-calibration objective. Let $p_{\Theta}$ be the language model. We minimize the negative log-likelihood
\begin{equation}
\label{eq:sft-loss}
\mathcal{L}(\Theta)
=
-\!\!\sum_{q\in\mathcal{D}_{\mathrm{sft}}}\!\!
\log p_{\Theta}\!\left(y_q\mid \mathcal{I}(q)\right),
\end{equation}
where $\mathcal{D}_{\mathrm{sft}}$ is the supervised fine-tuning set. We optimize this objective with LoRA\@ \cite{hu2021lora}. The base model remains frozen, and only low-rank parameters are updated. This objective trains the model to discriminate among candidates and to abstain when no suitable candidate is available, using a unified output space.

\subsubsection{Inference-time selective reranking}
At inference, the model output $\hat{y}_q$ is mapped to one of two actions:
\begin{equation}
\label{eq:reranking-action}
a(q)=
\begin{cases}
\operatorname{promote}(\hat{y}_q), & \hat{y}_q\in \operatorname{Name}(\mathcal{C}_{N}(q)),\\[2pt]
\operatorname{keep}, & \hat{y}_q=\varnothing \ \text{or}\ \hat{y}_q\notin \operatorname{Name}(\mathcal{C}_{N}(q))
\end{cases}.
\end{equation}
The final SAFE ranking is
\begin{equation}
\label{eq:safe-ranking}
\mathcal{R}_{\mathrm{SAFE}}(q)=
\begin{cases}
[\hat{y}_q]\oplus\bigl(\mathcal{R}_{\mathrm{RADF}}(q)\setminus[\hat{y}_q]\bigr),
& a(q)=\operatorname{promote}(\hat{y}_q),\\[2pt]
\mathcal{R}_{\mathrm{RADF}}(q),
& a(q)=\operatorname{keep}
\end{cases}.
\end{equation}
Promotion moves one valid candidate to rank one: here $[\hat{y}_q]$ is the singleton ranked list, and $\mathcal{R}_{\mathrm{RADF}}(q)\setminus[\hat{y}_q]$ denotes the ranked list with the promoted entity removed while the relative order of the remaining entities is preserved. Abstention or an invalid output leaves the RADF ranking unchanged. The second stage therefore acts as a candidate-validated decision-fusion module with an explicit fallback.

\section{Experiments}\label{sec:experiments}

\subsection{Datasets}
We use WN18RR, FB15k-237, and YAGO3-10. WN18RR is a leakage-reduced subset of WordNet \cite{miller1995wordnet,dettmers2018convolutional} and mainly contains lexical and hierarchical relations. FB15k-237 is derived from Freebase and removes inverse-relation leakage from FB15k \cite{bollacker2008freebase,toutanova2015observed}. YAGO3-10 is a subset of the multilingual YAGO3 \cite{mahdisoltani2015yago3,dettmers2018convolutional}. Each retained entity participates in at least ten relations. The dataset includes many descriptive relations about people, such as citizenship, gender, and profession. It is substantially larger than WN18RR and FB15k-237 in both the number of entities and the number of training triples. Table~\ref{tab:data} summarizes the dataset statistics.

\begin{table}[t]
\centering
\footnotesize
\setlength{\tabcolsep}{3pt}
\caption{Statistics of the three knowledge graph completion datasets.}
\label{tab:data}
\begin{tabular}{lrcrrr}
\toprule
\textbf{Dataset} & \textbf{\#entity} & \textbf{\#relation} & \textbf{\#train} & \textbf{\#valid} & \textbf{\#test} \\ \midrule
WN18RR & 40,943 & 11 & 86,835 & 3,034 & 3,134 \\
FB15k-237 & 14,541 & 237 & 272,115 & 17,535 & 20,466 \\
YAGO3-10 & 123,182 & 37 & 1,079,040 & 5,000 & 5,000 \\
\bottomrule
\end{tabular}
\end{table}

\subsection{Metrics}
We report mean reciprocal rank (MRR) and Hits@$K$ for $K\in\{1,3,10\}$. MRR averages the reciprocal rank of the gold entity across queries. Hits@$K$ is the proportion of queries whose gold entity appears within the first $K$ positions. Higher values indicate better ranking quality.
\rev{All ranking metrics follow the standard filtered protocol.}

We introduce three additional metrics for selective decision fusion. Let $\mathcal{Q}$ be the evaluation query set, and let $y_q^\star$ be the gold entity for query $q$. Let $r_q^{\mathrm{R}}$ and $r_q^{\mathrm{S}}$ denote its ranks before and after Stage~2, respectively. The \textbf{abstention rate} (AR) is
\begin{equation}
\label{eq:abstention-rate}
\mathrm{AR}
=\frac{1}{|\mathcal{Q}|}
\sum_{q\in\mathcal{Q}}
\mathbb{I}\!\left[\hat{y}_q=\varnothing\right].
\end{equation}
It measures how often the reranker defers to the RADF ranking. The literal model output \texttt{None} is mapped to $\varnothing$. After normalization, every evaluated output was either a listed candidate entity or \texttt{None}; we observed no invalid outputs. AR therefore equals the overall deferral rate in our experiments. Let $\mathcal{Q}_{\mathrm{com}}=\{q\in\mathcal{Q}\mid\hat{y}_q\in\mathcal{C}_N(q)\}$ be the set of queries with a valid candidate commitment. The \textbf{committed precision} (CP) is
\begin{equation}
\label{eq:committed-precision}
\mathrm{CP}
=\frac{1}{|\mathcal{Q}_{\mathrm{com}}|}
\sum_{q\in\mathcal{Q}_{\mathrm{com}}}
\mathbb{I}\!\left[\hat{y}_q=y_q^\star\right].
\end{equation}
This metric is Hits@1 conditioned on commitment and separates decision quality from abstention frequency. We define the numbers of gains and losses as
\begin{equation}
\label{eq:gains-losses}
\begin{aligned}
G&=\sum_{q\in\mathcal{Q}}
\mathbb{I}\!\left[r_q^{\mathrm{R}}>1\ \land\ r_q^{\mathrm{S}}=1\right],\\
L&=\sum_{q\in\mathcal{Q}}
\mathbb{I}\!\left[r_q^{\mathrm{R}}=1\ \land\ r_q^{\mathrm{S}}>1\right].
\end{aligned}
\end{equation}
The \textbf{net gain} (NG) is
\begin{equation}
\label{eq:net-gain}
\mathrm{NG}=G-L.
\end{equation}
A positive NG indicates that successful corrections outnumber harmful interventions.

\subsection{Baselines}
We compare SAFE with five groups of KGC methods. The embedding-based group includes TransE \cite{bordes2013translating}, ComplEx \cite{trouillon2016complex}, and RotatE \cite{sun2019rotate}. NBFNet \cite{zhu2021neural} represents graph neural reasoning. The PLM-based group includes KG-S2S \cite{chen2022knowledge}, CSProm-KG \cite{chen2023dipping}, and SimKGC \cite{wang2022simkgc}. The LLM-based group includes GS-KGC \cite{yang2025gs}, MPIKGC \cite{xu-etal-2024-multi}, MKGL \cite{guo2024mkgl}, DIFT \cite{liu2024finetuning}, and DrKGC \cite{xiao2025drkgc}, a recent retrieval-augmented LLM reranker with selective-prediction claims. The ensemble-based group includes DynaSemble \cite{nandi-etal-2024-dynasemble}, the closest point of comparison for our score-level fusion. We produced the expert scores of TransE, ComplEx, RotatE, SimKGC, CSProm-KG, and NBFNet under a controlled protocol for the fusion analysis; the reproduced ranking metrics of SimKGC, CSProm-KG, and NBFNet are reported in Table~\ref{tab:radf-fusion}, and their per-query outputs support the significance analysis \revb{(Section S1 of the Supplementary Material)}, whereas the remaining baseline values in Table~\ref{tab:results} are taken from the original publications.

\subsection{Implementation details}\label{subsec:setup}
Stage~1 combines CSProm-KG, NBFNet, and SimKGC on WN18RR; combines NBFNet, SimKGC, and TransE on FB15k-237; and combines TransE, ComplEx, and SimKGC on YAGO3-10. The expert pools and fusion configurations are fixed using development data before evaluation on the official test splits.

\rev{For Stage~2, we fine-tune Qwen3.5 backbones \cite{qwen2026qwen35} with 0.8B, 2B, 4B, and 9B parameters, using the 9B model by default; the default candidate-pool size is $N=20$, and inference uses greedy decoding.} \rev{Candidate-pool-size sensitivity is reported in the Supplementary Material \revb{(Figure S1)}.}
\revb{Complete reproducibility information is provided in the Supplementary Material: seeds, the development-data protocol, the full prompt template (Listing S1), the per-dataset SFT hyperparameters (Table S3), truncation rules, and the output-normalization and entity-matching procedure.} Expert scores were produced with the official implementations of the cited expert models.

\subsection{Main results}\label{subsec:main}

\begin{table}[htbp]
  \centering
  \caption{Main link-prediction results on WN18RR, FB15k-237, and YAGO3-10. All metrics are reported as percentages, with MRR multiplied by 100. \textbf{SAFE-RADF} uses RADF score fusion, and \textbf{SAFE} adds selective decision fusion with the 9B LLM and the default candidate-pool size $N=20$. Best and second-best values among the available reported entries are shown in bold and underline, respectively. Entries marked $^{\dagger}$ are reproduced by us under the controlled protocol of \S\ref{subsec:radf}; all other baseline values are taken from the original publications.}
  \label{tab:results}
  \setlength{\tabcolsep}{4pt}
  \small
  \resizebox{\linewidth}{!}{
      \begin{tabular}{l*{4}{c}|*{4}{c}|*{4}{c}}
    \toprule
    \multirow{2}{*}{Model} & \multicolumn{4}{c}{WN18RR} & \multicolumn{4}{c}{FB15k-237} & \multicolumn{4}{c}{YAGO3-10} \\
    \cmidrule(lr){2-5} \cmidrule(lr){6-9} \cmidrule(lr){10-13}
    & MRR & H@1 & H@3 & H@10 & MRR & H@1 & H@3 & H@10 & MRR & H@1 & H@3 & H@10 \\
    \midrule

    TransE~\cite{bordes2013translating} & 24.30 & 4.30 & 44.10 & 53.20 & 27.90 & 19.80 & 37.60 & 44.10 & 50.06 & 40.92 & 55.72 & 66.84 \\
    ComplEx~\cite{trouillon2016complex} & 44.40 & 41.20 & 47.00 & 50.40 & 28.10 & 19.90 & 30.10 & 44.60 & 47.96 & 39.59 & 52.71 & 63.63 \\
    RotatE~\cite{sun2019rotate} & 47.60 & 42.80 & 49.20 & 57.10 & 33.80 & 24.10 & 37.50 & 53.30 & 49.30 & 39.90 & -- & 67.10 \\

    NBFNet$^{\dagger}$~\cite{zhu2021neural} & 54.77 & 49.39 & 57.07 & 65.71 & 41.80 & 32.47 & 45.90 & 60.31 & -- & -- & -- & -- \\

    KG-S2S~\cite{chen2022knowledge} & 57.40 & 53.10 & 59.50 & 66.10 & 33.60 & 25.70 & 37.30 & 49.80 & -- & -- & -- & -- \\
    CSProm-KG$^{\dagger}$~\cite{chen2023dipping} & 57.22 & 52.06 & 59.03 & 67.77 & 34.29 & 25.59 & 37.70 & 51.73 & -- & -- & -- & -- \\
    SimKGC$^{\dagger}$~\cite{wang2022simkgc} & 67.01 & 59.51 & 71.95 & 80.46 & 33.73 & 25.30 & 36.38 & 51.00 & 26.77 & 19.11 & 28.92 & 41.58 \\

    GS-KGC~\cite{yang2025gs} & -- & 34.60 & 51.60 & -- & -- & 28.00 & 42.60 & -- & -- & -- & -- & -- \\
    MPIKGC-S~\cite{xu-etal-2024-multi} & 66.41 & 57.90 & 72.08 & 81.47 & 31.05 & 22.63 & 33.62 & 47.65 & -- & -- & -- & -- \\
    DIFT+SimKGC~\cite{liu2024finetuning} & 68.60 & 61.60 & 73.00 & 80.60 & 40.20 & 33.80 & 41.80 & 52.80 & -- & -- & -- & -- \\
    MKGL~\cite{guo2024mkgl} & 55.20 & 50.00 & 57.70 & 65.60 & 41.50 & 32.50 & 45.40 & 59.10 & -- & -- & -- & -- \\
    DrKGC~\cite{xiao2025drkgc} & 71.60 & 65.40 & \underline{75.70} & 81.30 & \underline{47.20} & \underline{40.60} & \underline{49.80} & 59.90 & -- & -- & -- & -- \\
    DynaSemble~\cite{nandi-etal-2024-dynasemble} & \underline{73.20} & \underline{66.90} & -- & \textbf{85.70} & 43.00 & 33.40 & -- & 62.00 & 50.60 & 41.30 & -- & \textbf{67.90} \\
    \midrule
    \multicolumn{13}{l}{\textbf{Ours}} \\
    \midrule
    SAFE-RADF & 71.67 & 65.00 & 75.56 & 84.59 & 45.10 & 35.95 & 49.52 & \underline{63.10} & \underline{52.57} & \underline{44.56} & \underline{57.16} & 67.24 \\
    SAFE & \textbf{74.86} & \textbf{69.48} & \textbf{77.81} & \underline{85.15} & \textbf{49.58} & \textbf{42.17} & \textbf{52.84} & \textbf{64.01} & \textbf{53.02} & \textbf{45.23} & \textbf{57.48} & \underline{67.30} \\
    \bottomrule
  \end{tabular}
  }
\end{table}

Table~\ref{tab:results} reports the main results. Stage~1 improves on the individual fusion experts but does not surpass DynaSemble on the available WN18RR metrics. Relative to DynaSemble, adding Stage~2 yields an MRR of 74.86 (versus 73.20) and a Hits@1 of 69.48 (versus 66.90) on WN18RR. However, SAFE remains 0.55 points lower in Hits@10 (85.15 versus 85.70), and DynaSemble does not report Hits@3. This comparison shows stronger top-rank accuracy without implying uniform dominance. Stage~2 also improves on SAFE-RADF across all three datasets. The complete SAFE model achieves MRR scores of 74.86 on WN18RR, 49.58 on FB15k-237, and 53.02 on YAGO3-10.
DrKGC, a dynamic-subgraph retrieval-augmented LLM reranker fine-tuned on Llama-3-8B, reports 65.40 Hits@1 and 71.60 MRR on WN18RR and 40.60 Hits@1 and 47.20 MRR on FB15k-237. SAFE exceeds DrKGC on every shared metric on both datasets ($+4.08$ Hits@1 and $+3.26$ MRR on WN18RR; $+1.57$ Hits@1 and $+2.38$ MRR on FB15k-237) without constructing query-specific subgraphs, and DrKGC does not report YAGO3-10 results.

The two fusion levels provide complementary gains. Stage~2 increases Hits@1 from 65.00 to 69.48 on WN18RR and from 35.95 to 42.17 on FB15k-237. YAGO3-10 also improves from 44.56 to 45.23. The larger changes in Hits@1 than in Hits@10 are consistent with a top-rank correction mechanism. \revb{All headline contrasts are significant under query-level paired tests ($p<0.001$), and three-seed re-training of the 2B reranker confirms the net gains exceed seed noise (Section S1 of the Supplementary Material).}

\subsection{Effectiveness of multi-expert fusion (Stage~1)}\label{subsec:radf}

Table~\ref{tab:radf-fusion} compares individual experts with RADF pools containing two to five experts on WN18RR and FB15k-237. The two-expert pool combines NBFNet and SimKGC on both datasets. On WN18RR, CSProm-KG, RotatE, and ComplEx are added successively to form the three-, four-, and five-expert pools. On FB15k-237, the three-expert pool adds TransE, and the four-expert pool then adds CSProm-KG. The five-expert pool instead combines ComplEx, CSProm-KG, NBFNet, RotatE, and SimKGC.

\begin{table}[t]
  \centering
  \caption{RADF performance across expert-pool sizes on WN18RR and FB15k-237. Dataset-specific compositions are defined in the text; best values in each column are bold.}
  \label{tab:radf-fusion}
  \setlength{\tabcolsep}{4pt}
  \small
  \resizebox{0.8\linewidth}{!}{
    \begin{tabular}{l*{4}{c}*{4}{c}}
    \toprule
    \multirow{2}{*}{Model / pool size} & \multicolumn{4}{c}{WN18RR} & \multicolumn{4}{c}{FB15k-237} \\
    \cmidrule(lr){2-5} \cmidrule(lr){6-9}
    & MRR & H@1 & H@3 & H@10 & MRR & H@1 & H@3 & H@10 \\
    \midrule
    \multicolumn{9}{l}{\textit{Single expert}} \\
    \midrule
    SimKGC (text) & 67.01 & 59.51 & 71.95 & 80.46 & 33.73 & 25.30 & 36.38 & 51.00 \\
    CSProm-KG (soft-prompt) & 57.22 & 52.06 & 59.03 & 67.77 & 34.29 & 25.59 & 37.70 & 51.73 \\
    NBFNet (GNN) & 54.77 & 49.39 & 57.07 & 65.71 & 41.80 & 32.47 & 45.90 & 60.31 \\
    \midrule
    \multicolumn{9}{l}{\textit{Fusion (RADF)}} \\
    \midrule
    2 experts & 71.61 & \textbf{65.25} & 75.24 & 83.98 & 44.79 & 35.49 & 49.17 & 63.09 \\
    3 experts & \textbf{71.67} & 65.00 & \textbf{75.56} & 84.59 & \textbf{45.10} & \textbf{35.95} & \textbf{49.52} & 63.10 \\
    4 experts & 71.57 & 64.88 & 75.46 & \textbf{84.60} & 45.03 & 35.78 & 49.47 & \textbf{63.18} \\
    5 experts & 71.29 & 64.58 & 75.01 & 84.47 & 44.70 & 35.36 & 49.13 & 63.07 \\
    \bottomrule
    \end{tabular}
  }
\end{table}

\textbf{RADF consistently improves over the strongest individual expert.} SimKGC gives the highest single-expert scores on WN18RR, whereas NBFNet performs best on FB15k-237. Every evaluated RADF configuration exceeds these dataset-specific single-expert baselines on all four metrics. The three-expert configuration raises MRR from 67.01 to 71.67 on WN18RR and from 41.80 to 45.10 on FB15k-237, corresponding to gains of 4.66 and 3.30 points. These results support the complete RADF rule in the evaluated settings.

\rev{Table~\ref{tab:radf-ablation} \revb{evaluates} the pools under ablated fusion rules and leave-one-expert-out (LOEO) variants, all \revb{computed} from the same frozen expert score files; \revb{the full-RADF variant exactly reproduces the RADF rankings of Table~\ref{tab:radf-fusion}}. Equal weighting sits 2.3--3.7 Hits@1 points below the full rule and Borda counting 5.8--6.4 points below, so the adaptive weighting drives the advantage over these degenerate baselines. The performance prior dominates ($\beta=1.0$ on WN18RR), with the dispersion prior adding $+0.45$ Hits@1 on FB15k-237. Removing SimKGC or NBFNet collapses Hits@1 to 58.66 on WN18RR and 26.79 on FB15k-237, identifying the load-bearing textual and structural experts, whereas removing CSProm-KG or TransE changes Hits@1 by at most $0.25$ points.}

\begin{table}[t]
  \centering
  \caption{Ablation family of the RADF fusion rule, \revb{computed} from the frozen expert score files \revb{(the three-expert pools used in the main results)}. $\beta$ is the convex interpolation coefficient selected on development data per direction; LOEO rows remove one expert and re-select $\beta$ on development data for the remaining pool.}
  \label{tab:radf-ablation}
  \setlength{\tabcolsep}{4.5pt}
  \small
  \begin{tabular}{lcc|cc}
    \toprule
    \multirow{2}{*}{Fusion variant} & \multicolumn{2}{c}{WN18RR} & \multicolumn{2}{c}{FB15k-237} \\
    \cmidrule(lr){2-3} \cmidrule(lr){4-5}
    & H@1 & MRR & H@1 & MRR \\
    \midrule
    Uniform ($1/K$) & 62.73 & 69.37 & 32.28 & 42.32 \\
    Borda count & 59.17 & 66.11 & 29.55 & 39.46 \\
    Dispersion-only ($\beta{=}0$) & 52.57 & 58.08 & 32.57 & 41.88 \\
    Performance-only ($\beta{=}1$) & 65.00 & 71.67 & 35.50 & 44.81 \\
    Full RADF (dev $\beta$) & \textbf{65.00} & \textbf{71.67} & \textbf{35.95} & \textbf{\revb{45.10}} \\
    \midrule
    LOEO $-$ SimKGC & 58.66 & 64.61 & 32.97 & 42.20 \\
    LOEO $-$ CSProm-KG & 65.25 & 71.61 & -- & -- \\
    LOEO $-$ NBFNet & 62.83 & 69.36 & 26.79 & 35.67 \\
    LOEO $-$ TransE & -- & -- & 35.93 & 45.05 \\
    \bottomrule
  \end{tabular}
\end{table}

\textbf{Performance depends on both pool size and expert composition} (Table~\ref{tab:radf-fusion}). On WN18RR, adding CSProm-KG to the two-expert pool increases MRR from 71.61 to 71.67. Adding RotatE reduces MRR to 71.57. Further adding ComplEx reduces MRR to 71.29, with all metrics below the three-expert values. On FB15k-237, adding TransE increases MRR from 44.79 to 45.10. Adding CSProm-KG reduces MRR to 45.03 but raises Hits@10 from 63.10 to 63.18. The five-expert pool replaces TransE with ComplEx and RotatE, and MRR declines to 44.70. These configurations therefore show non-monotonic returns, but they do not isolate expert count from expert identity. The leave-one-expert-out rows of Table~\ref{tab:radf-ablation} address this confound directly by holding the selection protocol fixed while varying composition. The three-expert pools selected on development-validation data provide the strongest overall balance, so we retain them for subsequent reranking experiments.

\subsection{Selective reranking (Stage~2)}\label{subsec:rerank}
Stage~2 performs selective decision fusion. The fine-tuned LLM promotes one candidate to rank~1 or abstains.

\subsubsection{Effect of reranker capacity}\label{subsec:scaling}

\begin{table}[t]
  \centering
  \caption{Effect of LLM size on selective decision fusion with $N=20$. AR, CP, and NG denote abstention rate, committed precision, and net gain, respectively. The best SAFE H@1, $\Delta$H@1, $\Delta$MRR, CP, and NG values within each dataset are shown in bold.}
  \label{tab:rerank-scale}
  \setlength{\tabcolsep}{4pt}
  \small
  \resizebox{\linewidth}{!}{
    \begin{tabular}{ll*{9}{c}}
    \toprule
    Dataset & Model & RADF H@1 & SAFE H@1 & $\Delta$H@1 (pt) & $\Delta$MRR (pt) & AR (\%) & CP (\%) & Gains & Losses & NG \\
    \midrule
    \multirow{4}{*}{WN18RR}
      & 0.8B & 65.00 & 64.25 & $-0.75$ & $-0.10$ & 8.5 & 68.8 & 271 & 318 & $-47$ \\
      & 2B & 65.00 & 66.02 & $+1.02$ & $+1.00$ & 15.5 & 74.7 & 327 & 263 & $+64$ \\
      & 4B & 65.00 & 69.27 & $+4.27$ & $+3.00$ & 13.8 & 77.9 & 432 & 164 & $+268$ \\
      & 9B & 65.00 & \textbf{69.48} & \textbf{+4.48} & \textbf{+3.20} & 18.8 & \textbf{81.9} & 436 & 155 & \textbf{+281} \\
    \midrule
    \multirow{4}{*}{FB15k-237}
      & 0.8B & 35.95 & 37.53 & $+1.58$ & $+1.20$ & 45.5 & 60.5 & 1517 & 873 & $+644$ \\
      & 2B & 35.95 & 38.90 & $+2.95$ & $+2.10$ & 42.9 & 61.6 & 2079 & 873 & $+1206$ \\
      & 4B & 35.95 & 38.91 & $+2.96$ & $+2.10$ & 43.0 & 61.7 & 2083 & 872 & $+1211$ \\
      & 9B & 35.95 & \textbf{42.17} & \textbf{+6.21} & \textbf{+4.50} & 35.7 & \textbf{62.6} & 4050 & 1507 & \textbf{+2543} \\
    \bottomrule
    \end{tabular}
  }
\end{table}

Table~\ref{tab:rerank-scale} shows that selective SFT improves the RADF baseline in seven of the eight model--dataset settings. The 9B backbone achieves the largest Hits@1 gain on both datasets, reaching $+4.48$ points on WN18RR and $+6.21$ points on FB15k-237. On WN18RR, the 0.8B model is the only negative setting, with a $\Delta$H@1 of $-0.75$ and an NG of $-47$. Its 8.5\% abstention rate accompanies more harmful commitments than successful corrections.

On WN18RR, committed precision rises from 68.8\% to 81.9\% between the 0.8B and 9B models, while losses fall from 318 to 155. Across both datasets, performance gains generally increase with backbone scale, but abstention rates and raw loss counts are not monotonic. Effective intervention therefore depends on decision quality and selective behavior in addition to model capacity.

\subsubsection{Effect of task-specific selective fine-tuning}\label{subsec:zeroshot}

\begin{table}[t]
  \centering
  \caption{Zero-shot and selective SFT reranking. For each backbone, both conditions use the same candidate pool, instruction, and decoding procedure. NG is measured relative to RADF\@. The final column reports the Hits@1 difference between selective SFT and zero-shot reranking.}
  \label{tab:zero-vs-sft}
  \setlength{\tabcolsep}{5pt}
  \small
  \resizebox{\linewidth}{!}{
    \begin{tabular}{llc*{3}{c}*{3}{c}c}
    \toprule
    \multirow{2}{*}{Dataset} & \multirow{2}{*}{Model} & \multirow{2}{*}{RADF H@1} & \multicolumn{3}{c}{Zero-shot} & \multicolumn{3}{c}{Selective SFT} & \multirow{2}{*}{SFT$-$zero} \\
    \cmidrule(lr){4-6} \cmidrule(lr){7-9}
    & & & H@1 & $\Delta$H@1 & NG & H@1 & $\Delta$H@1 & NG & \\
    \midrule
    \multirow{4}{*}{WN18RR}
      & 0.8B & 65.00 & 28.59 & $-36.41$ & $-2282$ & 64.25 & $-0.75$ & $-47$ & $+35.66$ \\
      & 2B & 65.00 & 15.67 & $-49.33$ & $-3092$ & 66.02 & $+1.02$ & $+64$ & $+50.35$ \\
      & 4B & 65.00 & 35.45 & $-29.55$ & $-1852$ & 69.27 & $+4.27$ & $+268$ & $+33.82$ \\
      & 9B & 65.00 & 41.46 & $-23.53$ & $-1475$ & 69.48 & $+4.48$ & $+281$ & $+28.02$ \\
    \midrule
    \multirow{4}{*}{FB15k-237}
      & 0.8B & 35.95 & 8.26 & $-27.69$ & $-11336$ & 37.53 & $+1.58$ & $+644$ & $+29.27$ \\
      & 2B & 35.95 & 15.82 & $-20.13$ & $-8240$ & 38.90 & $+2.95$ & $+1206$ & $+23.08$ \\
      & 4B & 35.95 & 25.99 & $-9.96$ & $-4078$ & 38.91 & $+2.96$ & $+1211$ & $+12.92$ \\
      & 9B & 35.95 & 30.27 & $-5.68$ & $-2327$ & 42.17 & $+6.21$ & $+2543$ & $+11.90$ \\
    \bottomrule
    \end{tabular}
  }
\end{table}

\begin{figure}[!t]
  \centering
  \includegraphics[width=\textwidth]{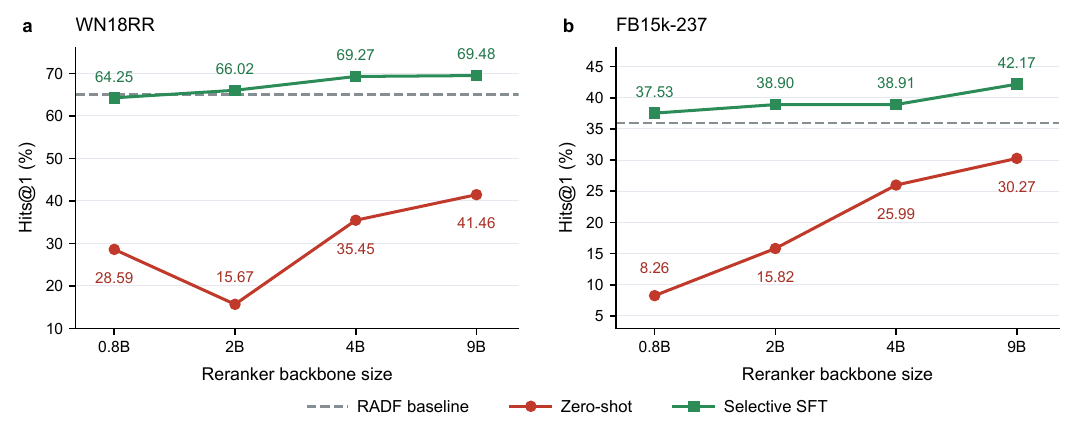}
  \caption{Hits@1 after zero-shot and selective SFT reranking: (a) WN18RR; (b) FB15k-237. The dashed RADF baselines are 65.00\% and 35.95\%, respectively. Zero-shot reranking decreases Hits@1 for every tested backbone, whereas selective SFT produces positive gains in seven of the eight settings.}
  \label{fig:zero-vs-sft}
\end{figure}

This control isolates task-specific selective fine-tuning: the two conditions use the same backbone, RADF candidate pool, instruction, and decoding procedure. Table~\ref{tab:zero-vs-sft} reports the exact metrics, while Figure~\ref{fig:zero-vs-sft} highlights the change in intervention behavior.

Without fine-tuning, every tested backbone reduces Hits@1 and produces a negative net gain. Selective SFT reverses this outcome in seven of the eight settings, showing that an abstention-enabled instruction alone does not produce reliable selection. The remaining exception is the 0.8B model on WN18RR, which improves substantially over its zero-shot counterpart but remains 0.75 points below RADF.

The Hits@1 recovery provided by selective SFT over zero-shot reranking is largest for the 2B model on WN18RR and the 0.8B model on FB15k-237. On FB15k-237, the zero-shot deficit narrows with model scale, but even the 9B backbone remains below RADF until fine-tuned. In this controlled comparison, task-specific supervision, rather than scale alone, separates destructive from beneficial reranking.

\subsubsection{Abstention is associated with candidate recoverability}\label{subsec:abstention}

\begin{table}[t]
\centering
\small
\setlength{\tabcolsep}{4pt}
\caption{Abstention behavior with $N=20$. \revb{In/out indicate whether the gold entity is inside/outside the reranker's candidate pool; Ratio is the out/in abstention-rate ratio. Protect, Doomed, and Missed partition abstained queries into correct RADF top-1, gold outside the pool, and gold in the pool below rank one, respectively. Values are percentages except Ratio.}}
\label{tab:abstention}
\begin{tabular}{ll*{6}{c}}
\toprule
Dataset & Model & $\Pr(\varnothing\mid\mathrm{in})$ & $\Pr(\varnothing\mid\mathrm{out})$ & Ratio & Protect & Doomed & Missed \\
\midrule
\multirow{2}{*}{WN18RR} & 9B & 12.4 & 66.8 & 5.4$\times$ & 15.8 & 41.4 & 42.8 \\
                            & 2B & 10.4 & 53.9 & 5.2$\times$ & 18.6 & 40.6 & 40.9 \\
\midrule
\multirow{2}{*}{FB15k-237} & 9B & 16.3 & 81.7 & 5.0$\times$ & 5.4 & 68.0 & 26.6 \\
                            & 0.8B & 27.7 & 87.4 & 3.2$\times$ & 10.0 & 57.2 & 32.8 \\
\bottomrule
\end{tabular}
\end{table}

The preceding results motivate a closer examination of selective behavior. Table~\ref{tab:abstention} conditions the abstention probability on whether the Top-$N=20$ candidate pool $\mathcal{C}_{N}(q)$ supplied to the reranker contains the gold entity, which determines whether candidate-constrained reranking can correct the query.

When the gold entity is absent, the 9B model abstains 66.8\% of the time on WN18RR and 81.7\% on FB15k-237. When it is present, the corresponding rates are 12.4\% and 16.3\%. These 5.4$\times$ and 5.0$\times$ differences show that abstention is strongly associated with candidate recoverability rather than uniformly applied across queries.

The abstention decomposition provides a complementary view. On FB15k-237, 68.0\% of abstained queries have their gold entity outside the candidate pool. Stage~2 cannot recover these answers. On WN18RR, 15.8\% of abstentions preserve an already-correct RADF top-1 prediction. Abstention that preserves an already-correct RADF top-1 prediction is not explicitly specified by the training labels. For every in-pool query, including those RADF already answers correctly, the target is the gold answer. The Protect behavior therefore emerges during training. These observations clarify when deferral preserves the RADF output and when recoverable but abstained cases remain a source of residual error.

\subsubsection{Calibration of the abstention signal and coverage--risk comparison}\label{subsec:calibration}

\begin{figure}[!t]
  \centering
  \includegraphics[width=0.62\linewidth]{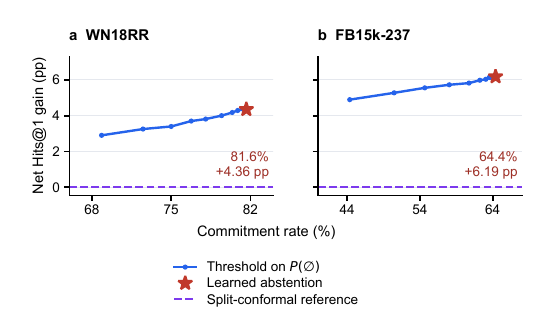}
  \caption{\rev{Net Hits@1 gain over RADF versus commitment rate for the 9B reranker: (a) WN18RR; (b) FB15k-237. Stars mark SAFE's learned abstention; dashed lines denote zero-gain split-conformal answer sets. The zero-commitment point has zero gain and is omitted.}}\label{fig:risk-coverage}
\end{figure}

\revb{The abstention-token probability doubles as an availability signal. First-token $P(\varnothing)$ distinguishes out-of-pool queries with an AUROC of 0.856--0.892 across the eight settings, though it is imperfectly calibrated (ECE 0.02--0.20), consistent with chat-LLM probabilities \cite{plaut2025miscalibrated}. Sweeping a post-hoc threshold on $P(\varnothing)$ yields a monotonically increasing net gain that saturates at the model's natural abstention point ($+4.36$ points at 81.6\% commitment on WN18RR), with the same pattern on FB15k-237 and every backbone scale; no tested truncation beats the learned policy (Figure~\ref{fig:risk-coverage}).}

\revb{The training-free alternative, split-conformal prediction on the fused scores \cite{zhu2025conformalized,zhao2024conformalized}, certifies containment but never reorders: nominal 95\% coverage requires averaging the entire 100-entity fused ranking (75\% still averages 28 entities on FB15k-237), so the net gain is zero at every level (full grid in Table S2 of the Supplementary Material). SAFE instead trades the distribution-free guarantee for a zero-harm fallback with measured ranking gains.}

\subsubsection{Alternative supervision conditions for abstention}\label{subsec:arms}

\revb{A natural objection is that any ``will-the-model-be-wrong'' signal would serve as well. We retrained Stage~2 under two alternative supervision conditions, holding the backbone, training-data budget, LoRA configuration, and checkpoint selection fixed (Table~\ref{tab:arms}). The correctness arm supervises with a verification-style signal sampled from the backbone (eight judgments per query, 52.5\% hit rate on WN18RR); it failed a direction-validity check on FB15k-237 and was not trained there. The forced-choice arm removes the abstention target entirely, labeling every query with the majority-vote candidate from the same eight samples, without using gold answers.}

\begin{table}[t]
  \centering
  \caption{Hits@1 of Stage~2 retraining arms. All arms share the backbone family, training data budget, LoRA configuration, and checkpoint-selection protocol \revb{as the availability arm in the main results}; only the supervision condition changes.}
  \label{tab:arms}
  \setlength{\tabcolsep}{4.5pt}
  \small
  \begin{tabular}{lcc|cc}
    \toprule
    \multirow{2}{*}{Arm} & \multicolumn{2}{c}{WN18RR} & \multicolumn{2}{c}{FB15k-237} \\
    \cmidrule(lr){2-3} \cmidrule(lr){4-5}
    & 2B & 9B & 2B & 9B \\
    \midrule
    RADF baseline & 65.00 & 65.00 & 35.95 & 35.95 \\
    Availability & \textbf{66.02} & \textbf{69.48} & \textbf{38.90} & \textbf{42.17} \\
    Correctness (verified) & 37.81 & 54.34 & -- & -- \\
    Forced-choice (no $\varnothing$) & 16.37 & 39.53 & 19.03 & 29.15 \\
    \bottomrule
  \end{tabular}
\end{table}

\revb{Both alternatives collapse (Table~\ref{tab:arms}). The forced-choice arm loses 6.8--48.6 Hits@1 points: without an abstention target the reranker must always overwrite the fused top-1, and post-hoc truncation cannot recover the loss. The correctness arm fails despite more accurate individual labels: on WN18RR, its net Hits@1 gain is $-10.66$ points at the 9B natural operating point, 15.14 points below the availability arm under the same training budget (Table~\ref{tab:arms}). The discriminating difference is that availability labels are exactly decidable at training time and carry no label noise, whereas the verification signal is a sampled judgment.}

\subsection{Case study}\label{subsec:case}

\begin{table}[!t]
\centering
\caption{Illustrative outcomes of the 9B reranker ($N=20$). Each row reports the query, the RADF ranking, the reranker action, and the resulting gold-entity rank. For an incorrect commitment, the candidate rank in parentheses is its position before reranking.}
\label{tab:case}
\begingroup
\small
\setlength{\tabcolsep}{5pt}
\renewcommand{\arraystretch}{1.18}
\begin{tabular}{@{}>{\raggedright\arraybackslash}p{2.9cm}>{\raggedright\arraybackslash}p{7.4cm}>{\raggedright\arraybackslash}p{4.8cm}@{}}
\toprule
\textbf{Behavior} & \textbf{Query and RADF evidence} & \textbf{Reranker action and outcome} \\
\midrule
\textbf{Deep-error rescue}\newline\emph{WN18RR}
& \textbf{Query:} $(teasing\_NN\_3,\ \_hypernym,?)$\newline
  \textbf{RADF:} gold \emph{combing\_NN\_1} at rank~12;
& \textbf{Action:} promote \emph{combing\_NN\_1}.\newline
  \textbf{Outcome:} gold rank $12\to1$ \checkmark \\
\addlinespace[3pt]
\textbf{Deep-error rescue}\newline\emph{FB15k-237}
& \textbf{Query:} $(Bill\_Clinton,\ jurisdiction\_of\_office,?)$\newline
  \textbf{RADF:} gold \emph{Arkansas} at rank~20;
& \textbf{Action:} promote \emph{Arkansas}.\newline
  \textbf{Outcome:} gold rank $20\to1$ \checkmark \\
\addlinespace[3pt]
\textbf{Selective abstention}\newline\emph{WN18RR}
& \textbf{Query:} $(space\_NN\_1,\ \_has\_part,?)$\newline
  \textbf{RADF:} gold \emph{location\_NN\_1} at rank~32, \newline outside the top-20 pool;
& \textbf{Action:} abstain ($\varnothing$) and retain the RADF order.\newline
  \textbf{Outcome:} gold rank $32\to32$ (unchanged) \\
\addlinespace[3pt]
\textbf{Plausible-alternative confusion}\newline\emph{FB15k-237}
& \textbf{Query:} $(Christina\_Aguilera,\ type\_of\_union,?)$\newline
  \textbf{RADF:} gold \emph{Marriage} at rank~1; top-3: \emph{Marriage}, \emph{Domestic partnership}, \emph{Civil union}.
& \textbf{Action:} promote \emph{Domestic partnership} (RADF rank~2).\newline
  \textbf{Outcome:} gold rank $1\to2$ $\boldsymbol{\times}$ \\
\bottomrule
\end{tabular}
\endgroup
\end{table}

Table~\ref{tab:case} presents four illustrative outcomes of the 9B reranker with $N=20$. The cases cover two deep-error rescues, selective abstention when the gold entity is unavailable, and a harmful commitment to a plausible alternative.

\noindent\textbf{Deep-error rescue.}\par\noindent
The first two examples show that successful corrections can reach deep into the candidate pool. For the WN18RR query $(teasing\_NN\_3,\ \_hypernym,?)$, \textit{combing\_NN\_1} appears at RADF rank~12. For the FB15k-237 query concerning Bill Clinton's jurisdiction of office, \textit{Arkansas} appears at rank~20. The reranker promotes both gold entities directly to rank~1.

\noindent\textbf{Selective abstention.}\par\noindent
For the $(space\_NN\_1,\ \_has\_part,?)$ query, the gold entity \textit{location\_NN\_1} is ranked 32nd and is therefore outside the top-20 pool. The model returns \texttt{None}, which is mapped to abstention and retains the RADF order. The gold rank is unchanged because Stage~2 cannot recover an entity that was not supplied to it.

\noindent\textbf{Residual failure (plausible-alternative confusion).}\par\noindent
The final example shows that semantic plausibility does not guarantee entity-level correctness. For the FB15k-237 query $(Christina\_Aguilera,\ type\_of\_union,?)$, RADF correctly ranks \textit{Marriage} first. The reranker instead selects \textit{Domestic partnership}, originally ranked second, and demotes the gold entity to rank~2.

Together, these cases show how score-level fusion supplies candidate evidence and how selective decision fusion promotes a candidate or preserves the RADF ranking. They also expose the two main boundaries of Stage~2: the gold entity must be present in the candidate pool, and a commitment must distinguish the exact entity from a plausible alternative.

\FloatBarrier

\section{Conclusion}\label{sec:conclusion}
We presented SAFE, a two-level information-fusion framework that combines relation-adaptive expert fusion with selective LLM reranking for knowledge graph completion. Results on WN18RR and FB15k-237 show improvements in retrieval quality and top-rank accuracy across the two stages. The limited YAGO3-10 evaluation shows the same positive trend. These findings support coordinating complementary expert evidence with selective decisions in the evaluated settings.

SAFE remains limited by the coverage and ordering quality of its top-$N$ candidate pool: missing answers cannot be recovered, and semantic ambiguity can still trigger harmful commitments. Future work will focus on raising the recall upper bound of the candidate pool and on further reducing ambiguity-induced commitment errors.

\section*{Acknowledgements}
This work was partly funded by the Noncommunicable Chronic Diseases-National Science and Technology Major Project (Grant 2026ZD0557106), the Guangdong Basic and Applied Basic Research Foundation (No. 2025B1515230008), the Key Areas Research plan of the Guangdong S\&T programme (Grant No. 2025B0101120008), the Province Natural Science Foundation of Guangdong, China (Grant 2024A1515011989 and 2025A1515012872).

\bibliographystyle{elsarticle-num}
\bibliography{references}

\clearpage
\setcounter{section}{0}
\renewcommand{\thesection}{S\arabic{section}}
\setcounter{table}{0}
\renewcommand{\thetable}{S\arabic{table}}
\setcounter{figure}{0}
\renewcommand{\thefigure}{S\arabic{figure}}
\phantomsection
\addcontentsline{toc}{section}{Supplementary Material}
\section*{Supplementary Material}

This appendix contains supplementary tables, a candidate-pool-size analysis, and reproducibility details for the main paper\revb{, including the full instruction template and the per-dataset SFT hyperparameters}.
\section{Additional fusion and comparison details}\label{app:details}

\revb{\textbf{Relation-level Friedman test.} SAFE achieves the lowest mean rank, and the mean-rank differences between SAFE and every reproduced baseline exceed the Nemenyi critical difference on both datasets (WN18RR: $\chi^{2}(4)=31.96$; FB15k-237: $\chi^{2}(3)=545.18$, both $p<10^{-5}$).}

\revb{\textbf{Effect sizes and confidence intervals.} All headline contrasts are significant under query-level paired tests (Wilcoxon signed-rank on ranks, McNemar on Hits@1; all $p<10^{-50}$). For the strongest single expert $\rightarrow$ SAFE-RADF step, paired reciprocal ranks yield Cohen's $d_z=0.19$ and Cliff's $\delta=0.11$ on WN18RR and $d_z=0.16$ and $\delta=0.09$ on FB15k-237, with MRR-difference bootstrap 95\% confidence intervals (10{,}000 resamples) of $[4.05, 5.27]$ and $[3.09, 3.48]$ points. For the SAFE-RADF $\rightarrow$ SAFE (9B) step, $d_z=0.15$ (95\% CI $[3.73, 5.25]$) on WN18RR and $d_z=0.17$ (CI $[5.86, 6.56]$) on FB15k-237.}

\revb{\textbf{Multi-seed variance.} Inference is deterministic (greedy decoding), so the only stochastic component of the pipeline is LoRA fine-tuning. Re-training the 2B reranker with three seeds gives Hits@1 of $65.95\pm0.25$ on WN18RR and $39.98\pm0.94$ on FB15k-237; the RADF$\rightarrow$SAFE net gains at this scale ($+0.95$ and $+4.03$ points) correspond to about $3.8$ and $4.3$ standard deviations of the seed noise.}

\revb{Table~\ref{tab:beta-sweep} reports the test-side sensitivity of RADF to the interpolation coefficient $\beta$ for the three-expert pools used in the main results, complementing the $\beta$ selection described in the main text. Table~\ref{tab:conformal-grid} lists the split-conformal answer-set statistics underlying the coverage--risk comparison in the calibration section of the main text.}

\begin{table}[H]
  \centering
  \caption{Test-side sensitivity of RADF to the interpolation coefficient $\beta$ (\revb{the three-expert pools used in the main results}; direction-specific development-selected values are $\beta=1.0$ on WN18RR and $(0.8, 0.7)$ on FB15k-237). The curve is monotone on WN18RR and single-peaked on FB15k-237.}
  \label{tab:beta-sweep}
  \setlength{\tabcolsep}{4pt}
  \small
  \begin{tabular}{lcc|cc}
    \toprule
    \multirow{2}{*}{$\beta$} & \multicolumn{2}{c}{WN18RR} & \multicolumn{2}{c}{FB15k-237} \\
    \cmidrule(lr){2-3} \cmidrule(lr){4-5}
    & H@1 & MRR & H@1 & MRR \\
    \midrule
    0.0 (dispersion-only) & 52.57 & 58.08 & 32.57 & 41.88 \\
    0.1 & 53.32 & 59.11 & 33.18 & 42.48 \\
    0.2 & 54.12 & 60.20 & 33.80 & 43.07 \\
    0.3 & 55.52 & 61.78 & 34.36 & 43.62 \\
    0.4 & 56.72 & 63.32 & 34.91 & 44.16 \\
    0.5 & 58.52 & 65.22 & 35.30 & 44.54 \\
    0.6 & 60.32 & 67.14 & 35.78 & 44.92 \\
    0.7 & 61.98 & 68.81 & \textbf{35.94} & \textbf{45.08} \\
    0.8 & 63.40 & 70.26 & 35.83 & 45.04 \\
    0.9 & 64.12 & 71.01 & 35.67 & 44.94 \\
    1.0 (performance-only) & \textbf{65.00} & \textbf{71.67} & 35.50 & 44.81 \\
    \bottomrule
  \end{tabular}
\end{table}

\begin{table}[H]
  \centering
  \caption{Split-conformal answer sets on the RADF fused scores: nominal level $1-\alpha$, realized marginal coverage on the test split, average prediction-set size, and commit rate (sets of size $\leq1$). Net gain under the commit rule described in the calibration section of the main text is zero at every row by construction.}
  \label{tab:conformal-grid}
  \setlength{\tabcolsep}{4pt}
  \small
  \begin{tabular}{lcc|cc|cc}
    \toprule
    \multirow{2}{*}{$\alpha$} & \multicolumn{3}{c}{WN18RR} & \multicolumn{3}{c}{FB15k-237} \\
    \cmidrule(lr){2-4} \cmidrule(lr){5-7}
    & Cov. & $|\mathcal{S}|$ & Commit & Cov. & $|\mathcal{S}|$ & Commit \\
    \midrule
    0.05 & 0.947 & 100.0 & 0.00 & 0.843 & 100.0 & 0.00 \\
    0.10 & 0.905 & 21.3 & 0.00 & 0.843 & 100.0 & 0.00 \\
    0.15 & 0.854 & 7.7 & 0.07 & 0.843 & 100.0 & 0.00 \\
    0.20 & 0.800 & 3.8 & 0.25 & 0.801 & 47.9 & 0.01 \\
    0.25 & 0.753 & 2.5 & 0.46 & 0.751 & 27.8 & 0.03 \\
    0.30 & 0.703 & 1.6 & 0.68 & 0.699 & 16.7 & 0.05 \\
    0.40 & 0.608 & 0.9 & 0.92 & 0.599 & 6.8 & 0.20 \\
    0.50 & 0.508 & 0.6 & 0.99 & 0.496 & 3.0 & 0.48 \\
    0.60 & 0.412 & 0.4 & 1.00 & 0.394 & 1.4 & 0.71 \\
    0.70 & 0.347 & 0.4 & 1.00 & 0.291 & 0.6 & 0.90 \\
    0.80 & 0.347 & 0.4 & 1.00 & 0.195 & 0.3 & 0.98 \\
    0.90 & 0.347 & 0.4 & 1.00 & 0.098 & 0.1 & 1.00 \\
    \bottomrule
  \end{tabular}
\end{table}

\section{Reproducibility details}\label{app:repro}

\revb{\textbf{Seeds.} The reported checkpoints use seed 42; seeds 43 and 44 serve the multi-seed analysis in Section~S1.}

\textbf{Development data.} The original validation split is partitioned 9:1 into development-training and development-validation subsets. The development-training subset supports the RADF coefficient and pool selection, the construction of the SFT supervision (availability labels derived from the RADF candidate lists), and fine-tuning; the development-validation subset is used for checkpoint selection (minimum validation loss). The official test split is touched only for final evaluation.

\textbf{Prompts, decoding, and output handling.} Stage~2 uses a fixed instruction template containing the incomplete triple, the known-entity description, and \revb{candidate names with descriptions} (system prompt: ``You are a helpful assistant!''). \revb{Training settings are listed in Table~\ref{tab:sfthp};} inference uses greedy decoding (temperature 0, maximum 1{,}024 new tokens). Model outputs are normalized and matched exactly against the candidate list; a match promotes that candidate to rank 1, while the literal output \texttt{None} maps to the abstention token $\varnothing$ and retains the RADF ranking.

\revb{The full instruction template is reproduced verbatim below. The placeholders are filled per query: \texttt{\{known\_name\}} and \texttt{\{relation\}} are the known entity and the relation, \texttt{\{known\_desc\}} is the known entity's description, and \texttt{\{candidates\}} is the candidate list rendered as name--description pairs. The reverse-direction prompt swaps the head and tail roles and reads \texttt{(?, \{relation\}, \{known\_name\})}. WN18RR and FB15k-237 use the description variant (Listing~\ref{lst:prompt-desc}); YAGO3-10 has no description corpus, so its prompts omit the description lines and list candidate names only.}

\noindent\begin{minipage}{\linewidth}
\begin{lstlisting}[caption={Instruction template with descriptions (WN18RR, FB15k-237).}, label={lst:prompt-desc}]
TASK: Potential Entity Selection

You are given an incomplete triple: ({known_name}, {relation}, ?) or (?, {relation}, {known_name}).

Input:
- Head entity: {known_name}
- Description of head entity: {known_desc}
- Candidate tail entities with descriptions: {candidates}

Task:
Select the **single most probable** candidate entity that can correctly complete the triple as the tail entity.

Selection criteria:
- The selected entity must be semantically relevant to the known entity.
- The selected entity must be consistent with the given relation.
- Use both the known entity description and the candidate descriptions to make the decision.
- Choose the entity with the highest plausibility.

Constraints:
- You must only select a single entity from the given candidate list.
- Do not generate any new entity.
- Do not provide explanations or reasoning.
- If you are not certain, output 'None'.

Output format:

Output the single best entity name (or 'None' if you are not certain).
\end{lstlisting}
\end{minipage}

\revb{Table~\ref{tab:sfthp} lists the per-dataset SFT hyperparameters of the Stage~2 reranker.}

\begin{table}[H]
  \centering
  \caption{SFT hyperparameters of the Stage~2 reranker. All settings are shared across the 0.8B--9B backbones and the three datasets unless stated otherwise.}
  \label{tab:sfthp}
  \small

  \begin{tabular}{lp{0.64\linewidth}}
    \toprule
    Setting & Value \\
    \midrule
    Fine-tuning method & LoRA on all linear modules \\
    LoRA rank / $\alpha$ / dropout & 8 / 16 / 0.0 \\
    Chat template & Qwen3.5, thinking mode disabled \\
    Learning rate & $1\times10^{-4}$, cosine schedule, 10\% warmup \\
    Epochs & 3 \\
    Effective batch size & 8 (2 per device $\times$ 4 accumulation steps) \\
    Numerical precision & fp16 \\
    Random seed & 42 \\
    Max input length & 3{,}000 (WN18RR, YAGO3-10) / 4{,}000 (FB15k-237) \\
    Checkpoint selection & dev-valid loss, every 200 steps (WN18RR); 500 (FB15k-237, YAGO3-10) \\
    \bottomrule
  \end{tabular}
\end{table}

\revb{\textbf{Expert implementations.} Expert scores were produced with the official implementations of the cited expert models; we did not retrain them.}

\section{\rev{Candidate-pool size and reranker capacity}}\label{app:pool}

\begin{figure}[H]
  \centering
  \includegraphics[width=\textwidth]{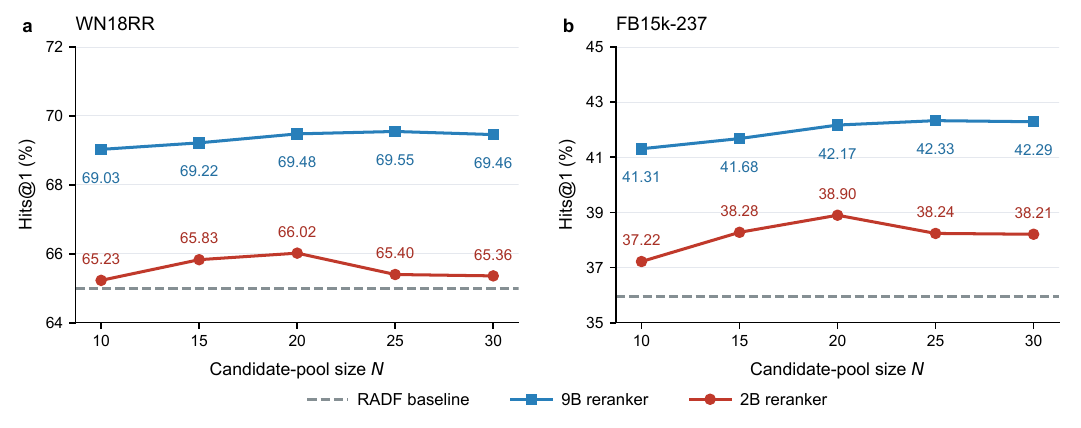}
  \caption{\rev{Effect of candidate-pool size on Hits@1 for the 2B and 9B rerankers: (a) WN18RR; (b) FB15k-237. The dashed RADF baselines are 65.00\% and 35.95\%, respectively. Performance peaks at $N=20$ for the 2B model and at $N=25$ for the 9B model on both datasets, followed by small declines.}}
  \label{fig:pool}
\end{figure}

\rev{\looseness=-1 Figure~\ref{fig:pool} shows a capacity-dependent trade-off in candidate-pool size. For the 9B reranker, increasing $N$ from 20 to 25 raises Hits@1 only from 69.48 to 69.55 on WN18RR and from 42.17 to 42.33 on FB15k-237. Performance then declines slightly at $N=30$. The 2B reranker instead peaks at $N=20$, with Hits@1 values of 66.02 and 38.90, and declines for both larger pools. Because larger pools lengthen the input context and increase training time, the small additional gains obtained by the 9B model do not offset the added cost. We therefore use $N=20$ throughout the main experiments as a common setting that balances performance and computation across model capacities.}

\end{document}